\documentclass[letterpaper]{article} 
\usepackage[preprint]{aaai2027}
\usepackage[hyphens]{url}  
\usepackage{graphicx} 
\usepackage{natbib}  
\usepackage{caption} 
\usepackage{booktabs}
\usepackage{amsmath}
\usepackage{amssymb}

\title{ExoRoute: Activity-Aware Exocentric Conditioning for Exocentric-to-Egocentric Video Generation}
\author{
    Xingyue Wang\textsuperscript{\rm 1},
    Jiun Tian Hoe\textsuperscript{\rm 1},
    Ping Hu\textsuperscript{\rm 2,\rm 3}\corresponding,
    Yap-Peng Tan\textsuperscript{\rm 1,\rm 2}
}
\affiliations{
    \textsuperscript{\rm 1}Nanyang Technological University, Singapore\\
    \textsuperscript{\rm 2}VinUniversity, Vietnam\\
    \textsuperscript{\rm 3}University of Electronic Science and Technology of China, China\\
    \{xingyue001,jiuntian001\}@e.ntu.edu.sg, chinahuping@gmail.com\\
    yp.t@vinuni.edu.vn, eyptan@ntu.edu.sg
}

\begin{document}

\maketitle

\begin{abstract}
Exocentric-to-egocentric video generation aims to synthesize first-person videos from corresponding third-person videos, potentially supporting world models and robotics that require first-person perception.
This task remains challenging because the two views differ drastically in visual perspective and interaction focus, resulting in weak spatial correspondence.
Existing methods commonly build an explicit spatial bridge to the target view: some rely on direct target-view cues (e.g., camera pose or seed frames) that are often unavailable in practical settings; others estimate structural proxies (e.g., hand pose or layout) whose cross-view estimation errors propagate directly into generation.
We instead exploit a fundamental cross-view invariance: the viewpoint gap changes how the activity appears, not the underlying activity itself.
To this end, we propose \textbf{ExoRoute}, which uses this shared activity context as the cross-view bridge, bypassing the need for a target-view structural proxy.
This bridge is realized through three complementary signals: (i) semantic context provides a global understanding of the activity and scene; (ii) directive anchors aggregate cues from interaction-relevant exocentric regions, limiting reliance on static backgrounds; and (iii) dense appearance adds patch-level visual detail.
Together, these signals condition a pretrained video diffusion generator through temporally aligned cross-attention with LoRA adaptation.
Experiments on EgoExo4D and Assembly101 show that our approach achieves the best performance in both video realism and egocentric fidelity.
\end{abstract}
\begin{links}
    \link{Code}{https://github.com/xywang000/ExoRoute}
\end{links}
\section{Introduction}

Watching a cooking tutorial, we see the cook from across the counter, yet we can imagine the same actions through the cook's own eyes: reaching for the knife, steadying the vegetables, and slicing over the cutting board. 
Exocentric-to-egocentric video generation aims to synthesize the corresponding egocentric (first-person) view from a given exocentric (third-person) video of the activity.
First-person video is more difficult to record, requiring a wearable camera, and is therefore comparatively scarce. Converting abundant exocentric videos into egocentric videos could provide useful first-person visual data for cross-view understanding, embodied learning, and world models~\cite{stadie2017third,torabi2018behavioral,ma2022vip,chen2025egoagent,tran2026egoexowmunlockingexovideo}.

\begin{figure}[t]
  \centering
  \includegraphics[width=\columnwidth]{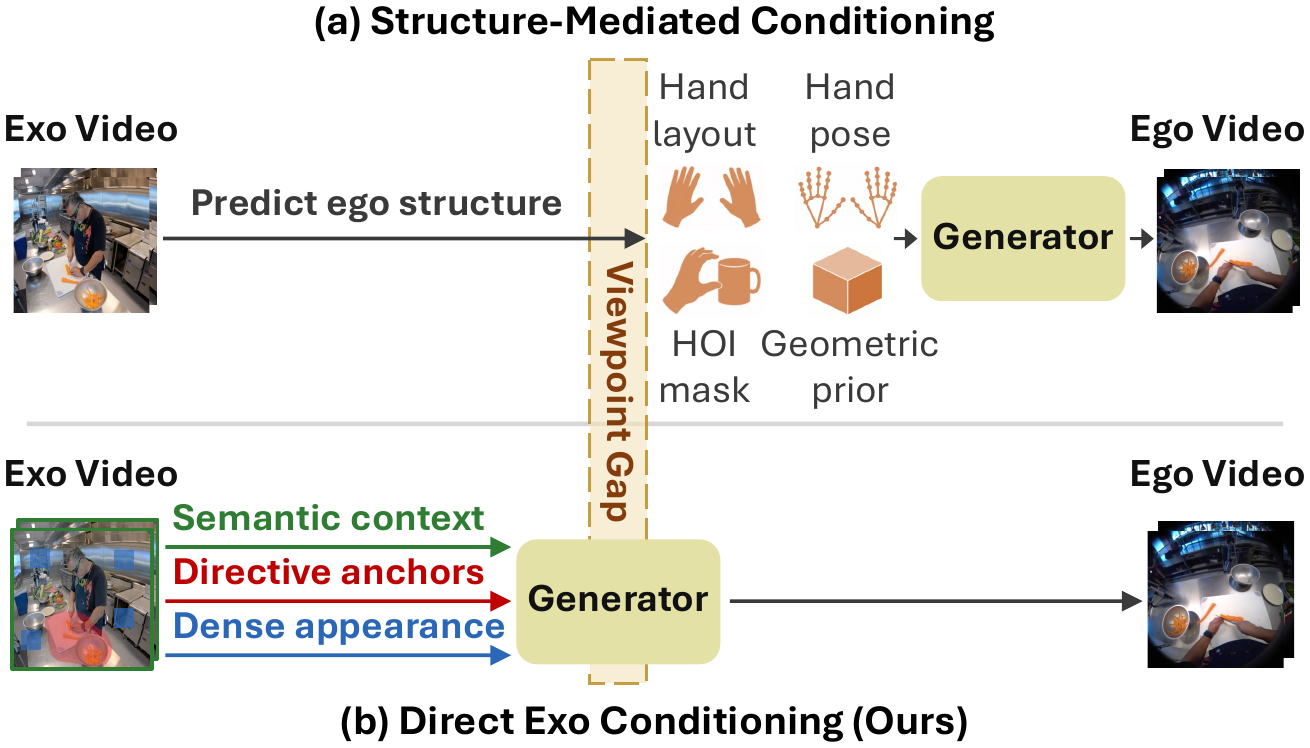}
  \caption{Two ways to cross the exocentric-to-egocentric viewpoint gap.
  (a)~Structure-mediated methods cross the viewpoint gap before generation by predicting a target-view structural proxy (e.g., a hand layout or hand pose); errors in this intermediate prediction can propagate into the generated video.
  (b)~Our approach instead supplies three complementary exocentric signals to a pretrained generator: semantic context for global activity understanding, directive anchors for interaction-relevant cues, and dense appearance for patch-level visual detail,
  resolving the viewpoint gap during generation without a separate structural proxy.}
  \label{fig:teaser}
\end{figure}

The core difficulty of this task stems from the severe geometric and contextual disparity between the two viewpoints.
The exocentric view is often wide and distant, capturing the actor within the surrounding scene; the egocentric view is close-up, highly dynamic, and centered on the ongoing interaction. 
As a result, the two views share weak direct visual correspondence. Regions that dominate the exocentric view are often irrelevant to the actor's perspective,
whereas the critical interaction details driving the first-person view are frequently \textit{small or partially occluded from an outside vantage point}. Nonetheless, because both views capture the exact same underlying event, ego-relevant grounding information is still present in the exocentric video; it is simply entangled with viewpoint-specific layouts, backgrounds, and perspective distortions.

A common strategy is to bridge this gap by enforcing an explicit target-view structure, in one of two ways.
The first relies on direct target-view cues as input, such as a target-view camera pose or an initial egocentric frame~\cite{kang2026egox,xu2025egoexo,cheng20244diff,mahdi2025exo2egosyn,liu2024exocentric,liu2021cross}, which ties their success to the availability of these signals.
The second paradigm avoids such privileged inputs by estimating an intermediate structural proxy from the exocentric observation (e.g., hand poses, layouts, or geometry-guided renderings~\cite{luo2024put,park2026egoworld}) to condition the generation process.
However, relying on an explicit structural proxy as the primary conditioning signal introduces a critical vulnerability: when this intermediate representation must be inferred from a distant exocentric perspective, its inherent tracking and estimation errors directly degrade the final generation quality (Fig.~\ref{fig:teaser}a).

Instead of predicting an explicit target-view structure, we exploit the view-invariant activity context: the viewpoint changes how an activity appears, not the underlying activity itself.
Although the two views are spatially misaligned, the exocentric video still preserves what is common to both views: what is happening, which actors and objects are involved, and how their interactions unfold over time.
Since modern video diffusion models excel at synthesizing visually realistic and temporally coherent videos~\cite{blattmann2023stable,yang2025cogvideox,wan2025wan}, we leverage this shared activity context as the cross-view bridge:
the exocentric video conveys what should be depicted, while the video diffusion generator determines how it appears from the first-person view.

To capture the underlying activity, we extract the hidden states from Qwen3-VL~\cite{bai2025qwen3vl}, a vision-language model (VLM), which encode the video into a contextual, language-grounded representation of the activity, while retaining token-level visual cues.
However, the features that align most readily across views are rarely the most vital for generation: stable backgrounds offer easier cross-view shortcuts, whereas the sparse interaction cues that should drive the first-person view are harder to localize.
To preserve both broad context and these sparse cues, \textbf{ExoRoute} organizes exocentric conditioning into three complementary signals (Fig.~\ref{fig:teaser}b):
\emph{Semantic context} retains the Qwen3-VL representation to encode the overall activity and scene dynamics.
\emph{Directive anchors} distill interaction-relevant cues by reading only from regions with prominent activity and motion, thereby preventing over-reliance on static backgrounds.
\emph{Dense appearance} augments these anchors with DINOv3 features~\cite{simeoni2025dinov3} from the same selected regions, supplying fine-grained patch-level visual cues.
Together, these signals condition the generator through temporally aligned cross-attention with LoRA adaptation, preserving frame-wise correspondence between the exocentric input and generated video.

Our contributions are: (1) We introduce \textbf{ExoRoute}, an exocentric-to-egocentric video generation framework that reframes cross-view conditioning around shared activity context rather than a predicted target-view structure.
(2) We realize this activity-aware conditioning by jointly routing global semantic context, directive anchors for interaction-relevant cues, and dense appearance into a pretrained video diffusion generator through temporally aligned cross-attention.
(3) Experiments on EgoExo4D and Assembly101 show that our approach achieves the best performance in video realism and egocentric fidelity across both datasets.

\section{Related Work}

\begin{figure*}[t]
  \centering
  \includegraphics[width=\textwidth]{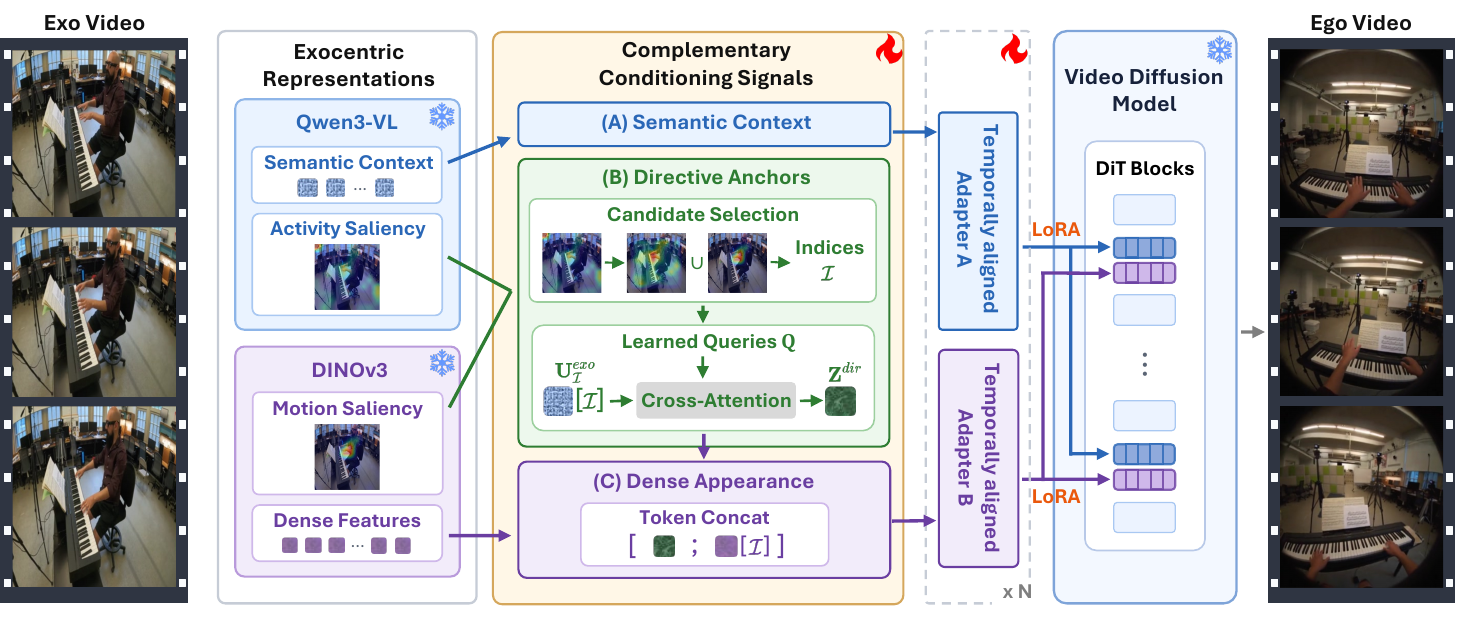}
  \caption{Overview of ExoRoute. Two frozen encoders (Qwen3-VL, DINOv3) extract exocentric representations, including semantic context, saliency maps, and dense features.
  Our method organizes them into three complementary conditioning signals: 
  (A)~semantic context provides global activity and scene information from VLM hidden states; 
  (B)~directive anchors aggregate interaction-relevant cues by using learned queries $\mathbf{Q}$ to cross-attend to candidate semantic tokens $\mathbf{U}^{exo}_{\mathcal{I}}$ selected by activity and motion saliency;
  (C)~dense appearance adds patch-level visual detail by concatenating DINOv3 dense-feature tokens from the same candidate regions with the directive anchors.
  The semantic context and the dense-enriched directive branches are injected across the diffusion transformer (DiT) blocks of a video diffusion model (Wan2.2) through temporally aligned cross-attention with LoRA adaptation.}
  \label{fig:overview}
\end{figure*}

\paragraph{Exo-to-Ego Video Generation.}
Synchronized ego-exo recordings have driven a variety of cross-view applications, ranging from representation learning and object-level correspondence~\cite{li2021ego,dou2024unlocking,zhang2026exo2ego,reilly2025my,su2026regionaligner,pan2026v,he2026egoexobench} to data-scaling pipelines for egocentric world models~\cite{tran2026egoexowmunlockingexovideo}.
Related work also studies dynamic scene understanding from egocentric 4D point clouds~\cite{huang2026understanding}.

Methods that directly synthesize egocentric video differ mainly in their inference inputs. 
Some rely on stronger input cues, such as target-view camera pose~\cite{cheng20244diff,kang2026egox}, 
multiple exocentric views with camera pose~\cite{liu2024exocentric,mahdi2025exo2egosyn}, 
or an initial egocentric frame with a propagated hand-object interaction (HOI) mask~\cite{xu2025egoexo}.
Others operate from a single exocentric video, mostly predicting an intermediate target-view structural proxy:
Exo2Ego~\cite{luo2024put} predicts an egocentric hand layout, whereas EgoWorld~\cite{park2026egoworld} builds first-person priors from point clouds, hand poses, and VLM-generated text; both subsequently synthesize frames with image diffusion.
However, since these structural proxies must be estimated across the large viewpoint gap, their inaccuracies become part of the conditioning supplied to the pretrained generator.
WorldWander~\cite{song2026worldwander} instead conditions the generator by concatenating the full sequence of low-level exocentric latents with the target sequence.
In contrast, we bridge the two views through the underlying activity: we decompose the exocentric input into global semantics, interaction-relevant cues, and fine-grained appearance, without constructing explicit target-view structure.

\paragraph{Video Diffusion and Visual Conditioning.}
In cross-view image translation, PI-Trans~\cite{ren2023pi} uses a target-view semantic map to guide synthesis.
Large-scale video diffusion models provide strong generative priors for realistic and coherent video synthesis~\cite{blattmann2023stable,yang2025cogvideox,wan2025wan}, motivating extensive work on controllable generation.
Existing approaches inject spatial conditions (e.g., layouts or masks) through input concatenation~\cite{xing2024make}, dedicated branches such as ControlNet~\cite{zhang2023controlnet}, or spatiotemporal context adapters such as VACE~\cite{jiang2025vace},
while IP-Adapter encodes reference images as visual tokens accessed through decoupled cross-attention~\cite{ye2023ipadaptertextcompatibleimage}.
Although spatial conditioning is well-suited when explicit target-view structures are available, single exocentric videos provide only weak spatial correspondence to the target view.
We therefore condition the generator on exocentric tokens carrying semantic and visual cues, using temporally aligned cross-attention to preserve frame-wise correspondence.

\section{Method}

\begin{figure}[t]
  \centering
  \includegraphics[width=\columnwidth]{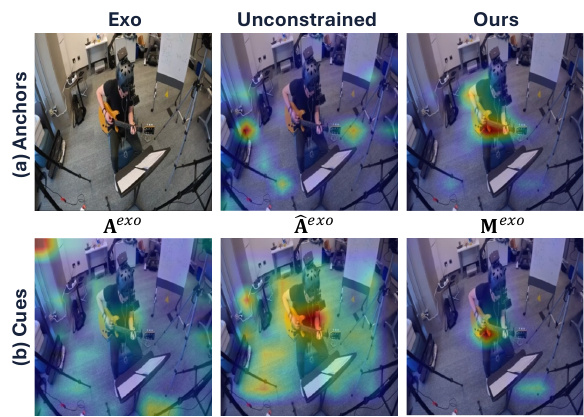}
  \caption{Directive anchors limit the background shortcut.
  (a)~\emph{Anchors}: learned directive-anchor attention. Without the candidate constraint, attention drifts toward background regions (Unconstrained), whereas our anchors concentrate on the player and guitar (HOI attention mass: $10.9\%$ for Unconstrained vs.\ $35.4\%$ for ours, measured using automatically extracted HOI masks).
  (b)~\emph{Cues}: the two saliency maps used to construct the candidate set, activity saliency $\mathbf{A}^{exo}$ (border-suppressed to $\hat{\mathbf{A}}^{exo}$) and motion saliency $\mathbf{M}^{exo}$.}
  \label{fig:heatmap}
\end{figure}

Given an exocentric clip $\mathbf{X}^{exo}\in\mathbb{R}^{T\times H\times W\times 3}$,
we synthesize the egocentric clip $\hat{\mathbf{Y}}^{ego}$ of the same activity from the first-person view. 
At inference, only $\mathbf{X}^{exo}$ is observed, with no target-view cues.

As shown in Fig.~\ref{fig:overview}, ExoRoute combines VLM semantic context, interaction-focused directive anchors, and DINO appearance features.
The semantic context and dense-enriched anchors condition the generator through temporally aligned cross-attention, with LoRA adaptation.

\subsection{Exocentric Representations}

We first extract exocentric representations from two frozen pretrained models.

\paragraph{VLM Representations.}
From Qwen3-VL-8B~\cite{bai2025qwen3vl}, a VLM with hidden width $D{=}4096$, 
we extract two prompt-conditioned signals using a fixed prompt:
\emph{``Focus on the most localized interaction cues involved in the ongoing activity, especially the active body parts and any task-relevant object or tool if present.''}
Since Qwen3-VL uses a causal multimodal decoder, the order of the prompt and video tokens controls how information flows between them.
The \emph{semantic context} $\mathbf{F}^{exo}\in\mathbb{R}^{T_v\times S\times D}$ consists of the video-token hidden states from a fixed intermediate decoder layer (the 12th from the top) under a prompt-before-video ordering, so the prompt conditions the video-token representations.
The \emph{activity saliency} $\mathbf{A}^{exo}\in\mathbb{R}^{T_v\times S}$ is extracted in a separate video-before-prompt pass, so prompt tokens attend back over the video tokens.
We average this prompt-to-video attention over attention heads, prompt tokens, and three intermediate layers (the 8th, 12th, and 16th from the top), then normalize over the video tokens, producing a soft cue for activity-related regions, which are typically broad, covering the person and surrounding context.

\paragraph{DINO Representations.}
From DINOv3-L~\cite{simeoni2025dinov3} (feature width $d{=}1024$), we extract \emph{dense features} $\mathbf{D}^{exo}\in\mathbb{R}^{T_v\times N\times d}$, per-frame patch features that provide fine-grained structure and appearance.
To identify temporally evolving regions, we compute the cosine distance between dense features $\mathbf{D}^{exo}$ at consecutive frames and spatially pool the resulting patch scores onto the VLM token grid, yielding a \emph{motion saliency} map $\mathbf{M}^{exo}\in\mathbb{R}^{T_v\times S}$.
This map highlights localized, temporally changing regions, complementing the broader activity saliency.

At the training stage, we extract the corresponding representations $\mathbf{F}^{ego}$, $\mathbf{A}^{ego}$, and $\mathbf{M}^{ego}$ from the paired egocentric clip to supervise the directive anchors.

\subsection{Semantic Context: What Is Happening}
The activity evolves throughout the clip, making frame-wise temporal correspondence essential for egocentric generation.
With global cross-attention, each latent frame reads the entire semantic-context sequence, mixing cues from different moments.
We therefore introduce \emph{temporally aligned cross-attention}, restricting each latent frame to the semantic context from the corresponding time.

Implementing this alignment requires reconciling the different temporal grids of the semantic context and the video generator.
Wan2.2~\cite{wan2025wan} is a latent video diffusion model in which a 3D variational autoencoder (VAE) compresses the video into $T_l$ latent frames and a diffusion transformer (DiT) denoises the patchified latent tokens.
The semantic context $\mathbf{F}^{exo}$ instead contains $T_v$ temporal positions over the same clip duration.
Because both grids have fixed temporal support, their correspondence is known in advance. We use a learned token-wise projection $\mathbf{P}_{ctx}$ to map the context to width $D_w$, then apply parameter-free temporal averaging onto the DiT latent grid:
\begin{equation}
  \mathbf{Z}^{ctx} = \operatorname{Resample}_{T_v\rightarrow T_l}\!\bigl(\mathbf{P}_{ctx}(\mathbf{F}^{exo})\bigr)
  \in \mathbb{R}^{T_l \times S \times D_w}.
  \label{eq:resample}
\end{equation}
For each latent frame $f$, $\mathbf{Z}^{ctx}_{f}\in\mathbb{R}^{S\times D_w}$ denotes its temporally aligned semantic context.
For each selected DiT block $l$, we group the DiT tokens by latent frame, with $\mathbf{H}_{l,f}$ denoting the hidden tokens at frame $f$.
Each latent frame attends only to its corresponding context:
\begin{equation}
  \mathbf{H}_{l,f} \leftarrow \mathbf{H}_{l,f}
  + g_{1}\cdot\operatorname{CA}_{1}\!\bigl(\operatorname{LN}(\mathbf{H}_{l,f}),\,
  \mathbf{Z}^{ctx}_{f}\bigr).
  \label{eq:global_inject}
\end{equation}
The gate $g_1$ is initialized to $1$.

\subsection{Directive Anchors: What to Emphasize}

While the semantic context describes the entire scene, the hands, tools, and interactions that are vital to the first-person view are small and easily overwhelmed by dominant background tokens.
We therefore distill $K$ compact directive anchors $\mathbf{Z}^{dir}$ to capture these interaction-relevant signals.
A naive design allows the anchors to attend freely to all exocentric tokens to match the egocentric view.
However, this introduces a shortcut: stable scene cues are easier to align across the substantial viewpoint gap than small, dynamic interaction regions, so the anchors default to encoding the background rather than the hands and tools (Fig.~\ref{fig:heatmap}a Unconstrained).
We counter this by constraining where the directive anchors read and supervising what they encode.

\paragraph{Candidate-Constrained Anchor Resampler.}
Rather than attending to all semantic context tokens, the directive anchors pool information exclusively from a \emph{candidate subset} selected by two complementary saliency cues (Fig.~\ref{fig:heatmap}b): the activity saliency $\mathbf{A}^{exo}$ and the motion saliency $\mathbf{M}^{exo}$.
To identify this subset, we retain the top-scoring tokens from each cue and take their union.
Combining the two cues yields a robust candidate selection: the broad coverage of the activity map and the precision of the motion map complement each other, maintaining reliable localization even when one signal is weak or noisy.

However, the spatial breadth of $\mathbf{A}^{exo}$ introduces a drawback: its prompt-driven attention frequently spills over onto irrelevant border regions like the ceiling or floor, thereby diluting the signal on the primary action area. To mitigate this, we suppress the border tokens and renormalize the map:
\begin{equation}
  \hat{a}^{exo}_{j}=\operatorname{Norm}\bigl([\,a^{exo}_{j}-\lambda_b\,\bar{a}^{exo}\,b_{j}\,]_{+}\bigr),
  \quad b_{j}{=}\mathbf{1}[j\in\mathcal{B}],
  \label{eq:boundary}
\end{equation}
where $\mathcal{B}$ denotes the set of border tokens, $\bar{a}^{exo}$ represents the per-frame mean, $[\,\cdot\,]_{+}{=}\max(\cdot,0)$ clips negative values to zero, and $\operatorname{Norm}(\cdot)$ denotes per-frame $\ell_1$ normalization over the video tokens.
With the activity map cleaned, we form the candidate set $\mathcal{I}$ as the union of the top $N_c$ tokens of $\hat{\mathbf{A}}^{exo}$ and of $\mathbf{M}^{exo}$:
\begin{equation}
  \mathcal{I}=\operatorname{Top}\nolimits_{N_c}(\hat{\mathbf{A}}^{exo})\,\cup\,\operatorname{Top}\nolimits_{N_c}(\mathbf{M}^{exo}).
  \label{eq:candidates}
\end{equation}
We extract the semantic context at these candidate positions and project them via a learned mapping $\phi$, yielding the candidate semantic tokens $\mathbf{U}^{exo}_{\mathcal{I}}{=}\{\phi(\mathbf{F}^{exo}_j):j\in\mathcal{I}\}$.
Finally, $K$ learned anchor queries $\mathbf{Q}{=}\{\mathbf{q}_k\}_{k=1}^{K}$ aggregate features from these candidate tokens using a Perceiver resampler~\cite{alayrac2022flamingo}:
\begin{equation}
  \mathbf{Z}^{dir}=\operatorname{FFN}_{\mathrm{res}}\!\bigl(\operatorname{CA}_d(\mathbf{Q},\,\mathbf{U}^{exo}_{\mathcal{I}})\bigr),
  \label{eq:slot}
\end{equation}
where $\operatorname{CA}_d$ denotes cross-attention and $\operatorname{FFN}_{\mathrm{res}}$ represents a residual feed-forward block.
By restricting the keys and values to $\mathbf{U}^{exo}_{\mathcal{I}}$, non-candidate tokens never enter the anchors' attention, blocking the background shortcut by construction.

\begin{figure}[t]
  \centering
  \includegraphics[width=\columnwidth]{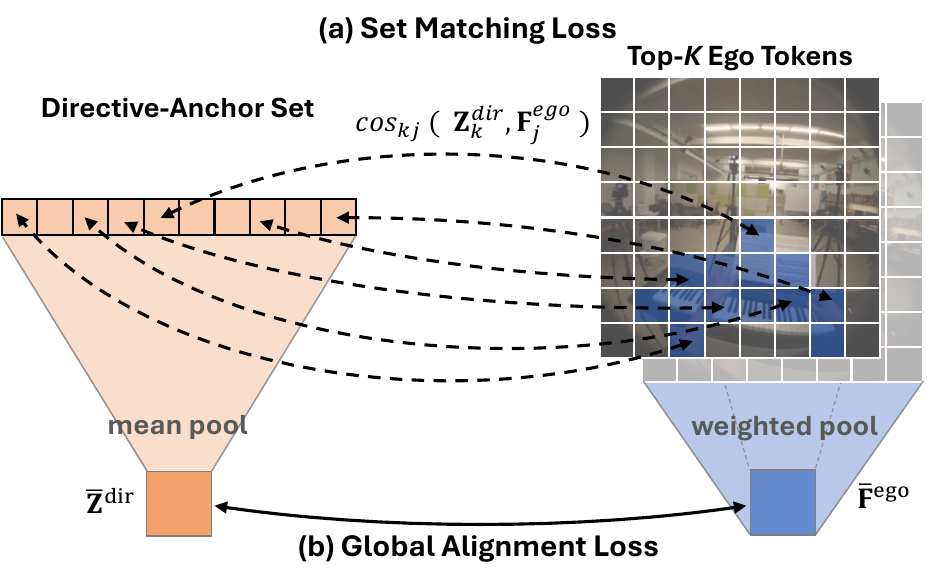}
  \caption{Egocentric teacher supervision. We supervise the directive anchors with paired egocentric VLM features at two granularities: (a) Chamfer-style set matching between the directive anchor set and the top-$K$ salient egocentric tokens, and (b) global alignment between the mean-pooled directive anchors and a prior-weighted egocentric summary.}
  \label{fig:ego_supervision}
\end{figure}

\paragraph{Egocentric Teacher Supervision.}
The directive anchors are extracted from the exocentric video, but they must carry the interaction semantics needed for \emph{first-person} generation.
During pre-training, we use the paired egocentric VLM features $\mathbf{F}^{ego}$ as a semantic teacher (Fig.~\ref{fig:ego_supervision}), distilling the anchors without enforcing a rigid geometric exo--ego correspondence.
Specifically, we score the egocentric feature tokens with the same activity-and-motion criterion employed during exocentric candidate selection, yielding a teacher prior $\mathbf{P}^{ego}$.
This prior defines two supervision targets: the set of the $K$ most salient egocentric tokens $\{\mathbf{F}^{ego}_j\}_{j\in\mathcal{T}}$ with $\mathcal{T}{=}\operatorname{Top}_{K}(\mathbf{P}^{ego})$, and a single prior-weighted summary over all egocentric tokens, $\bar{\mathbf{F}}^{ego}{=}\sum_j p^{ego}_j\,\mathbf{F}^{ego}_j$.

After projecting each directive anchor into the egocentric feature space, we supervise the anchors at two granularities.
A \emph{global alignment} loss provides a coarse but stable constraint, aligning the mean anchor $\bar{\mathbf{Z}}^{dir}{=}\tfrac{1}{K}\sum_k\mathbf{Z}^{dir}_k$ with the summary vector to capture the overall interaction content (Fig.~\ref{fig:ego_supervision}b).
On top of it, a bidirectional \emph{set matching} loss (a Chamfer-style distance in cosine feature space) spreads the individual anchors across these salient egocentric tokens using the pairwise cosine similarity $c_{kj}{=}\cos(\mathbf{Z}^{dir}_k,\mathbf{F}^{ego}_j)$, $k{=}1,\dots,K$, $j\in\mathcal{T}$ (Fig.~\ref{fig:ego_supervision}a):
\begin{gather}
  \mathcal{L}_{global}=1-\cos\bigl(\bar{\mathbf{Z}}^{dir},\bar{\mathbf{F}}^{ego}\bigr),\\
  \mathcal{L}_{set}=\tfrac{1}{2K}\bigl[\textstyle\sum_k(1-\max_{j} c_{kj})+\sum_{j}(1-\max_k c_{kj})\bigr]. \label{eq:setloss}
\end{gather}
Matching in both directions ensures every anchor is used and every salient egocentric cue is covered, without a fixed one-to-one assignment.
To discourage redundancy among directive anchors, we introduce an additional diversity loss $\mathcal{L}_{div}$ that penalizes their pairwise squared cosine similarity. The full objective is $\mathcal{L}_{dir}=\mathcal{L}_{global}+\lambda_1\mathcal{L}_{set}+\lambda_2\mathcal{L}_{div}$, with $\lambda_1{=}0.5$ and $\lambda_2{=}0.1$.

\subsection{Dense Appearance: What It Looks Like}

While the directive anchors distill interaction-relevant cues, they remain compact and spatially coarse.
In contrast, the dense features $\mathbf{D}^{exo}$ preserve rich, patch-level visual details.
To inject these fine-grained appearance cues without introducing noise from irrelevant regions, we enrich the directive anchors by sampling exclusively from the previously identified candidate subset $\mathcal{I}$.
Mapping $\mathcal{I}$ to the finer dense-feature grid, we extract the corresponding subset $\mathbf{D}^{exo}_{\mathcal{I}}$.
These selected dense-feature tokens are projected into the directive-anchor dimensionality via a linear mapping $\psi$. To maintain spatial and modality awareness, we augment them with a 2D sinusoidal positional embedding $\mathbf{e}_p$ and a type embedding $\mathbf{e}_d$, while the directive anchors receive their own type embedding $\mathbf{e}_a$.
The finalized representations are then concatenated to form the augmented sequence $\mathbf{Z}^{sup}$:
\begin{equation}
  \mathbf{Z}^{sup} =
  [\,\mathbf{Z}^{dir} + \mathbf{e}_a;\;
  \psi(\mathbf{D}^{exo}_{\mathcal{I}}) + \mathbf{e}_{p,\mathcal{I}} + \mathbf{e}_d\,].
  \label{eq:dino_concat}
\end{equation}
As with the semantic context, $\mathbf{Z}^{sup}$ is temporally resampled across the $T_l$ latent frames. For each latent frame $f$, the corresponding latent slice $\mathbf{Z}^{sup}_f$ is injected in parallel into the DiT blocks via a dedicated temporally aligned cross-attention $\operatorname{CA}_2$:
\begin{equation}
  \mathbf{H}_{l,f}\leftarrow\mathbf{H}_{l,f}
  +g_{2}\operatorname{CA}_{2}\bigl(\operatorname{LN}(\mathbf{H}_{l,f}),\mathbf{Z}^{sup}_{f}\bigr),
  \label{eq:dir_inject}
\end{equation}
where the gate $g_2$ is initialized to $1$.

\subsection{Generation Objective}

The core generative architecture operates on a rectified-flow objective~\cite{liu2023flow} within the VAE latent space.
We substitute the native text prompts with a learned task embedding, 
while the semantic-context and dense-enriched directive branches provide global context and interaction-focused conditioning through temporally aligned cross-attention.
Let $c=\{\mathbf{Z}^{ctx},\mathbf{Z}^{sup}\}$ represent the joint conditioning set.
Given the 3D VAE encoder $\mathcal{E}$, the clean target egocentric latent is encoded as $\mathbf{z}_1=\mathcal{E}(\mathbf{Y}^{ego})$. 
With standard Gaussian noise $\mathbf{z}_0\sim\mathcal{N}(0,\mathbf{I})$, and the interpolated latent trajectory $\mathbf{z}_\tau=(1-\tau)\mathbf{z}_0+\tau\mathbf{z}_1$, we optimize the rectified-flow loss:
\begin{equation}
  \mathcal{L}_{gen} = \mathbb{E}_{\tau,\mathbf{z}_0,\mathbf{z}_1}\bigl[\,
  \lVert \mathbf{v}_\theta(\mathbf{z}_\tau,\tau,c) - (\mathbf{z}_1-\mathbf{z}_0)\rVert_2^2\,\bigr],
  \label{eq:flow_loss}
\end{equation}
where $\mathbf{v}_\theta$ is the network prediction.
After pretraining, the anchor extractor is updated using only $\mathcal{L}_{gen}$.
At inference, all components of the conditioning set $c$ are computed exclusively from the exocentric video $\mathbf{X}^{exo}$, and the generated latent is decoded to yield the final first-person video $\hat{\mathbf{Y}}^{ego}$.

\section{Experiments}

\subsection{Experimental Setup}

\begin{figure*}[t]
  \centering
  \includegraphics[width=\textwidth]{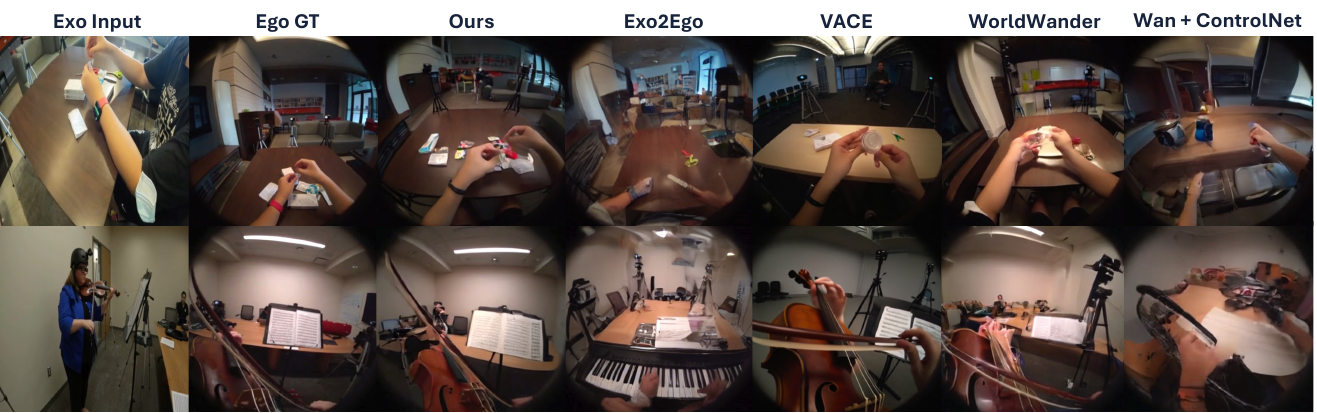}
  \caption{Qualitative comparison on EgoExo4D. Columns, left to right: exocentric input, ground-truth egocentric frame, Ours (ExoRoute), Exo2Ego, VACE, WorldWander, and Wan + ControlNet.}
  \label{fig:qualitative}
\end{figure*}

\begin{table*}[t]
\centering
{\small
\setlength{\tabcolsep}{4pt}
\begin{tabular}{@{}l@{\hspace{6pt}}ccccc@{\hspace{14pt}}ccccc@{}}
\toprule
& \multicolumn{5}{c}{EgoExo4D} & \multicolumn{5}{c}{Assembly101} \\
\cmidrule(lr){2-6} \cmidrule(lr){7-11}
Method & FVD$\downarrow$ & FID$\downarrow$ & LPIPS$\downarrow$ & PSNR$\uparrow$ & R3M-D$\downarrow$ & FVD$\downarrow$ & FID$\downarrow$ & LPIPS$\downarrow$ & PSNR$\uparrow$ & R3M-D$\downarrow$\\
\midrule
Exo2Ego~\cite{luo2024put} & 995.46 & 70.14 & 0.574 & 13.58 & 3.098 & 667.35 & 64.54 & 0.503 & 11.01 & 1.854\\
VACE~\cite{jiang2025vace} & 318.89 & 53.18 & 0.608 & 12.63 & 3.152 & 308.15 & 65.10 & 0.553 & 9.86 & 1.807\\
WorldWander~\cite{song2026worldwander} & 73.11 & 24.38 & 0.542 & 14.44 & 2.389 & 29.37 & 17.44 & 0.448 & 12.00 & 0.912\\
\midrule
Wan + caption & 176.06 & 40.56 & 0.609 & 12.70 & 3.525 & 127.40 & 79.63 & 0.537 & 10.58 & 1.869\\
Wan + ControlNet & 222.01 & 51.70 & 0.560 & 14.46 & 2.647 & 46.48 & 26.88 & 0.463 & 11.68 & 1.210\\
Wan + ControlNet + HOI mask & 208.91 & 50.92 & 0.555 & 14.75 & 2.668 & 50.32 & 31.15 & 0.465 & 11.85 & 1.197\\
\midrule
ExoRoute (ours) & \textbf{69.94} & \textbf{21.14} & \textbf{0.526} & \textbf{14.82} & \textbf{2.293} & \textbf{27.92} & \textbf{15.75} & \textbf{0.429} & \textbf{12.37} & \textbf{0.885}\\
\bottomrule
\end{tabular}
}
\caption{Quantitative results on EgoExo4D and Assembly101. We compare external baselines (top) and controlled Wan2.2 variants (middle) on both datasets. Best results per dataset are highlighted in bold.}
\label{tab:main}
\end{table*}

\paragraph{Dataset and Implementation.}
We curate $62{,}000$ training and $14{,}750$ test pairs from EgoExo4D~\cite{grauman2024ego}, a synchronized ego-exo dataset covering diverse activities and scenes, and $23{,}250$ training and $4{,}400$ test pairs from Assembly101~\cite{sener2022assembly101}, a multi-view assembly dataset.
Training and test splits are take-disjoint for EgoExo4D and recording-disjoint for Assembly101.
The semantic-context layer, anchor count $K$, and candidate budget $N_c$ are selected on an EgoExo4D configuration set that shares no clips or takes with the final test set.
Each clip contains $17$ frames resized to $320{\times}320$.
We adopt Wan2.2-TI2V-5B as the base generator, keep its DiT backbone frozen, adapt it with LoRA (rank 64), and inject the two conditioning branches into blocks 8--23.
Training is conducted on a single RTX 6000 Ada GPU (48 GB) with an effective batch size of $8$ via gradient accumulation.
\paragraph{Baselines.}
Among task-specific methods, we compare with Exo2Ego~\cite{luo2024put}, an image-diffusion proxy-based method, and WorldWander~\cite{song2026worldwander}, a video-based latent-concatenation method.
EgoWorld~\cite{park2026egoworld} is omitted because its released code does not include the proxy-construction stage required for reproduction.
Beyond task-specific methods, we include VACE~\cite{jiang2025vace}, a general-purpose conditional video generation framework.
To isolate the effect of conditioning design from the generator, we further include Wan2.2-based controlled variants: caption, ControlNet~\cite{zhang2023controlnet}, and ControlNet with exocentric HOI masks automatically extracted using Grounding DINO~\cite{liu2024grounding} and SAM~2~\cite{ravi2025sam}.
All methods are evaluated under the same input setting and evaluation protocol.
\paragraph{Metrics.}
We assess generation quality using distributional realism and paired fidelity.
For distributional realism, we report Fr\'echet Video Distance (FVD)~\cite{unterthiner2018towards} for video-level spatio-temporal quality and Fr\'echet Inception Distance (FID)~\cite{heusel2017gans} for frame-level visual quality.
For paired fidelity, we compare each generated frame against the synchronized ground-truth egocentric frame, using LPIPS~\cite{zhang2018unreasonable} for perceptual similarity and PSNR for pixel-level accuracy.
We further report R3M-D~\cite{nair2022r3m}, a manipulation-relevant feature distance in the embedding space of a model pretrained on large-scale egocentric human video.

\subsection{Quantitative Results}

Table~\ref{tab:main} shows that ExoRoute achieves the best performance on both EgoExo4D and Assembly101.
On EgoExo4D, WorldWander is the strongest baseline and uses the same Wan2.2-5B backbone.
Compared with WorldWander, ExoRoute improves all five metrics, with notable gains in FID.
Caption and ControlNet conditioning expose complementary limitations: caption conditioning provides activity semantics without spatial grounding, yielding strong FVD but weak paired fidelity, whereas source-view spatial control improves paired fidelity but transfers poorly across the viewpoint gap, degrading FVD and FID.
Adding the exocentric HOI mask brings marginal and mixed changes because it adds a localized spatial constraint rather than complementary activity semantics.
VACE remains weak in paired fidelity despite video and caption conditioning.
Exo2Ego performs worst on FVD, consistent with its frame-wise image-generation design.

On Assembly101, ExoRoute maintains its clear advantage, while the ControlNet variants become more competitive in this fixed-camera tabletop setting, where cross-view spatial correspondence is more regular.
PSNR remains low because pixel-wise comparison penalizes plausible target-view variations that are not determined by the exocentric input~\cite{blau2018perception}.
Overall, ExoRoute's gains are largest when cross-view correspondence is weak.

\subsection{Qualitative Results}

Figure~\ref{fig:qualitative} shows representative qualitative comparisons.
Exo2Ego recovers the coarse scene yet produces implausible hand configurations and occasional incorrect objects.
With visual and caption conditioning, VACE captures the high-level activity but fails to match the specific action state and scene appearance.
Conditioning only on exocentric visual cues, WorldWander preserves the global scene and activity but loses fine-grained hand details under large viewpoint changes,
whereas Wan + ControlNet fails to maintain spatial coherence, producing fragmented target-view structures.
In contrast, ExoRoute produces the closest match to the egocentric view in activity, hand configuration, and scene structure.

\subsection{Ablation Studies}

\begin{figure}[t]
  \centering
  \includegraphics[width=\columnwidth]{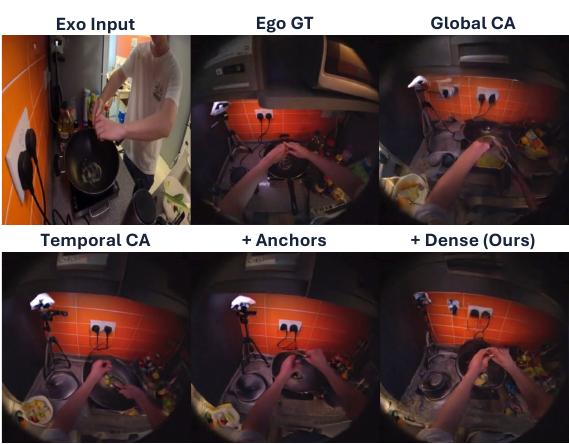}
  \caption{Qualitative ablation of conditioning design. Top row (left to right): exocentric input, egocentric ground truth, and semantic context with global cross-attention (CA). Bottom row: global CA replaced by temporally aligned CA, $+$~directive anchors, and $+$~dense appearance (ours).}
  \label{fig:progression}
\end{figure}

\paragraph{Conditioning Design.}
Table~\ref{tab:abl-paths} compares conditioning combinations, while Figure~\ref{fig:progression} illustrates the progression from global CA to the full model.
Temporally aligned cross-attention (CA) yields the largest FVD improvement and a more coherent first-person structure.
Adding either anchors or dense appearance improves the aligned semantic baseline; combining both achieves the best results across all five metrics.
The semantic+dense variant without anchors is separately trained with the same candidate regions, conditioning interface, and training schedule as the full model.

\begin{table}[t]
\centering
{\small
\setlength{\tabcolsep}{2pt}
\begin{tabular}{@{}cccccccc@{}}
\toprule
Align. & Anchor & Dense & FVD$\downarrow$ & FID$\downarrow$ & LPIPS$\downarrow$ & PSNR$\uparrow$ & R3M-D$\downarrow$\\
\midrule
-- & -- & -- & 206.52 & 34.11 & 0.550 & 14.75 & 2.469\\
$\checkmark$ & -- & -- & 90.90 & 24.54 & 0.539 & 14.70 & 2.371\\
$\checkmark$ & -- & $\checkmark$ & 73.03 & 23.06 & 0.532 & 14.78 & 2.334\\
$\checkmark$ & $\checkmark$ & -- & 72.85 & 22.27 & 0.531 & 14.78 & 2.312\\
$\checkmark$ & $\checkmark$ & $\checkmark$ & \textbf{69.94} & \textbf{21.14} & \textbf{0.526} & \textbf{14.82} & \textbf{2.293}\\
\bottomrule
\end{tabular}
}
\caption{Conditioning design ablation. All variants use semantic context. Align. replaces global CA with temporally aligned CA; Anchor and Dense denote directive anchors and dense appearance. Best in bold.}
\label{tab:abl-paths}
\end{table}

\paragraph{Directive-Anchor Learning.}
Table~\ref{tab:anchor-ablations} ablates egocentric teacher supervision and candidate-set construction.
Removing teacher supervision causes the largest degradation, demonstrating the importance of distilling first-person interaction semantics into the anchors.
Without the candidate constraint, attention can drift toward static backgrounds (Fig.~\ref{fig:heatmap}a), degrading overall performance.
Activity and motion saliency provide complementary signals, favoring FVD/FID and R3M-D, respectively.
Their union improves FVD and FID over either cue alone, while suppressing spurious border responses yields the best overall performance.
We select $K{=}24$ and $N_c{=}18$ based on sensitivity analyses on the configuration set.
On this configuration set, with a fixed training subset and budget, adding set matching and diversity regularization to global alignment reduces FVD from 182.22 to 174.97 and 170.33, respectively.
Diversity regularization also reduces inter-anchor cosine similarity from 0.860 to 0.035 and increases effective rank from 4.97 to 14.98.

\begin{table}[t]
\centering
{\small
\setlength{\tabcolsep}{1.5pt}
\begin{tabular}{@{}lccccc@{}}
\toprule
Variant & FVD$\downarrow$ & FID$\downarrow$ & LPIPS$\downarrow$ & PSNR$\uparrow$ & R3M-D$\downarrow$\\
\midrule
w/o teacher supervision & 92.51 & 23.65 & 0.539 & 14.74 & 2.360 \\
\midrule
w/o candidate constraint & 85.67 & 23.46 & 0.537 & 14.77 & 2.358 \\
Activity saliency only & 79.04 & 23.07 & 0.534 & 14.75 & 2.346 \\
Motion saliency only & 82.35 & 23.41 & 0.536 & 14.76 & 2.330 \\
Union w/o suppression & 75.76 & 22.71 & 0.534 & 14.75 & 2.338 \\
\midrule
Full directive anchors & \textbf{72.85} & \textbf{22.27} & \textbf{0.531} & \textbf{14.78} & \textbf{2.312} \\
\bottomrule
\end{tabular}
}
\caption{Directive-anchor learning ablation. We ablate egocentric teacher supervision and candidate-set construction (candidate constraint, saliency cues, and border suppression) before adding dense appearance. Best in bold.}
\label{tab:anchor-ablations}
\end{table}

\section{Conclusion}
We presented \textbf{ExoRoute}, which reframes exocentric-to-egocentric video generation around shared activity context rather than a predicted target-view structure.
To realize this principle, we route semantic context, interaction-focused directive anchors, and dense appearance into a pretrained video diffusion generator through temporally aligned cross-attention with LoRA adaptation.
Across EgoExo4D and Assembly101, our approach achieves the best performance in both video realism and egocentric fidelity, demonstrating that activity-aware conditioning can bridge large viewpoint gaps using only the exocentric video at inference.
Our conditioning specifies what the egocentric video should depict, while its physical plausibility largely depends on the pretrained generator's prior; whether such generated videos benefit robotics and world-model training remains to be validated.
\section*{Acknowledgments}
This work is partially supported by the Sichuan Science and Technology Program (Grant No. 2025YFMS0004).

\bibliography{aaai2027}

\end{document}